\pdfoutput=1
\ifdefined\pdfminorversion
\fi
\documentclass{teleai}

\usepackage[numbers,sort&compress]{natbib}
\usepackage{amsmath,amsfonts,amssymb}
\usepackage[T1]{fontenc}
\usepackage{lmodern}
\usepackage{graphicx,booktabs,tabularx,colortbl}
\usepackage[nopatch=eqnum]{microtype}
\usepackage{enumitem}
\usepackage{needspace}
\usepackage{xurl}
\usepackage{marvosym}

\graphicspath{{figs/}}

\AtBeginDocument{\setlength{\abovedisplayskip}{7pt plus 2pt minus 2pt}\setlength{\belowdisplayskip}{7pt plus 2pt minus 2pt}}

\definecolor{rowhl}{gray}{0.945}%
\definecolor{subhdr}{gray}{0.965}%
\definecolor{rulegray}{gray}{0.75}%
\newcommand{\submidrule}{\arrayrulecolor{rulegray}\specialrule{0.35pt}{2.5pt}{2.5pt}\arrayrulecolor{black}}

\newcommand{\tablenote}[1]{\par\smallskip\noindent{\footnotesize #1\par}}
\setlist{nosep,topsep=4pt}
\hypersetup{
  pdfauthor={Xuelong Li, Xin Zhang, Yabo Chen, Haibin Huang, Chi Zhang},
  pdftitle={1080p Video Transmission at 1 kbps},
  pdfkeywords={AI Flow, Ultra-low-bitrate video transmission, Action-driven generative transmission}
}

\title{1080p Video Transmission at 1\,kbps}
\newcommand{\correspondingmark}{\textsuperscript{\Letter}}
\DeclareRobustCommand{\authorlink}[2]{\href{mailto:#1}{\textcolor{black}{#2}}}
\author{\authorlink{xuelong_li@ieee.org}{Xuelong Li}\correspondingmark}
\author{\authorlink{x_zhang25@m.fudan.edu.cn}{Xin Zhang}}
\author{\authorlink{chenyb44@chinatelecom.cn}{Yabo Chen}}
\author{\authorlink{huanghb28@chinatelecom.cn}{Haibin Huang}}
\author{\authorlink{zhangc120@chinatelecom.cn}{Chi Zhang}}
\affiliation{Institute of Artificial Intelligence (TeleAI), China Telecom, Shanghai, China}
\DeclareRobustCommand{\contactemail}[1]{\href{mailto:#1}{\texttt{\detokenize{#1}}}}
\contribution{\correspondingmark\,Corresponding author: \contactemail{xuelong_li@ieee.org}}
\metadata[Keywords]{\parbox[t]{\dimexpr\linewidth-4.2cm\relax}{AI Flow; Ultra-low-bitrate video transmission;\\Action-driven generative transmission}}

\abstract{
Conventional video codecs exploit spatial and temporal redundancy but make limited use of generative priors at the receiver.
Within the AI Flow framework, we propose \emph{action-driven generative transmission}.
The sender transmits sparse visual references together with \emph{actions}---compact signals that describe how the scene evolves.
In our implementation, RGB keyframes establish the visual state of the scene, while a compressed sequence of monocular depth maps serves as an action proxy.
At the receiver, a pretrained video generator provides a prior over appearance and motion.
Conditioned on both streams, the frozen model synthesizes native 1080p video at 24 frames per second (fps), trading additional computation at the receiver for lower bandwidth requirements.
We further reduce the bitrate by stabilizing background depth estimates, interpolating depth maps at the receiver, and selectively refreshing foreground regions when the background remains stable.
We evaluated the system on 108 sequences spanning fixed surveillance, indoor interactions, general static scenes, and broadcast portraits.
With depth sampled at 6\,fps and selective RGB updates, the mean payload bitrate was 6.44\,kbps.
Sending only the initial RGB keyframe and sampling depth at 1.5\,fps reduced the mean payload bitrate to 2.33\,kbps, with perceptual distance (DISTS) increasing from 0.085 to 0.102.
On eight selected sequences, the single-keyframe configuration averaged 0.90\,kbps.
These results highlight the potential of separating scene appearance from temporal dynamics to enable ultra-low-bitrate video transmission through generative reconstruction.
}

\begin{document}
\maketitle

\section{Introduction}\label{sec:intro}

\begin{figure}[tbp]
\centering
\includegraphics[width=\textwidth]{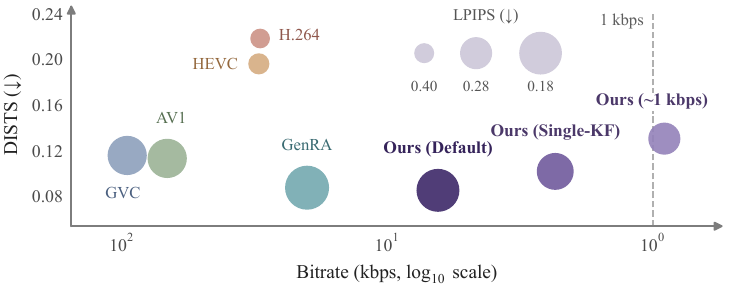}
\caption{Rate--fidelity comparison on native 1080p24 video across standard codecs, generative codecs, and our method (6.44 and 2.33\,kbps on 108 clips; 0.90\,kbps on 8 clips). Bitrate decreases left to right on a $\log_{10}$ scale, DISTS is shown vertically (lower is better), and larger circles denote lower LPIPS.}\label{fig:teaser}
\end{figure}

Video links in remote surveillance, maritime monitoring, emergency response, and near-Earth networks~\cite{li2024vicinagearth} may offer only a few kilobits per second per camera.
Sending occasional snapshots conserves bandwidth, but a brief event can begin and end between snapshots.
The challenge is to convey what happens in those intervals within the same limited bit budget.

At a bitrate of 1\,kbps and a frame rate of 24 frames per second (fps), the average transmission budget is approximately 42 bits per frame.
An uncompressed 1080p RGB frame with 8 bits per channel contains nearly 50 million bits.
Conventional video coding standards, including H.264~\cite{wiegand2003h264}, HEVC~\cite{sullivan2012hevc}, and AV1~\cite{han2021av1}, exploit spatial and temporal redundancy through predictive coding, transform coding, and entropy coding.
Learned video codecs~\cite{mentzer2022vct} further exploit statistical dependencies through learned representations and probability models.
At extremely low bitrates, however, the limited capacity available for encoding motion information and prediction residuals leads to substantial losses in spatial detail and temporal fidelity.

A pretrained video generator at the receiver can draw on learned regularities in appearance and motion to synthesize visual details from compact conditioning signals~\cite{rombach2022ldm,ho2022vdm,xi2026vdn}.
Within the AI Flow framework~\cite{shao2024aiflow,an2026aiflow}, this allocation of resources illustrates the computation--bandwidth--memory (CBM) trade-off~\cite{fan2026cbm,chen2026gentrans}.
The receiver devotes memory to storing the model and computation to synthesis, reducing the amount of information the sender needs to transmit.

The Shannon--Weaver framework distinguishes signal fidelity from the effectiveness of communication~\cite{shannon1948math,shannon1949book}.
A reconstruction can look realistic even when it differs from the source~\cite{blau2018perception}.
Consider two recordings of a river crossing with identical RGB keyframes a minute apart.
A rescue boat passes through the scene in only one of the recordings.
Given the same two keyframes, a generator can synthesize details along the riverbank, but it cannot determine whether the boat passed, when it appeared, or which path it took.
To distinguish the two recordings, the receiver needs evidence from the intervening frames.

Generative Video Compression (GVC)~\cite{chen2026gvc} encodes video into compact visual latents for reconstruction by a generative decoder.
GenRA~\cite{zhao2026genra} adapts a pretrained video autoencoder into a discrete tokenizer and jointly optimizes the tokenizer and entropy model for compression.
Both methods encode appearance and motion in a learned representation.
Appearance and motion, however, often change on different timescales.
During a broadcast interview, for instance, the speaker's pose can change from frame to frame while the lighting, clothing, and studio background remain stable for minutes.

We exploit this difference in \textbf{action-driven generative transmission}.
Sparse RGB keyframes establish the visual \emph{state} of the scene.
Drawing on world models~\cite{ha2018worldmodels} and latent-action representations~\cite{bruce2024genie}, we use a separate stream to convey how the scene evolves between keyframes.
In recorded video, the encoder observes the effects of motion but generally has no access to the commands that caused it.
We call the signal derived from these observations an \emph{action proxy}.

We use monocular depth~\cite{ranftl2022midas} as the action proxy because it describes the visible surfaces at each sampled instant.
In the river example, depth samples taken during the passage can trace the boat's path even if it is absent from both RGB keyframes.
If the boat passes entirely between samples, the receiver still has no evidence of the event.

One advantage of depth over optical flow arises when an occluded surface comes back into view.
As a speaker moves a hand away from the face, optical flow can track the hand, but the newly exposed part of the face has no visible correspondence in the preceding frame.
The current depth map provides a geometric estimate for that region without requiring such a match.
Successive maps trace the boundary between the hand and the face, while the RGB reference supplies facial detail.
When the text on a stationary display changes, the depth map can remain unchanged, and the receiver may need an RGB update.

To reduce the bitrate of the depth stream, we stabilize depth estimates in persistent background regions and transmit temporally subsampled depth maps.
The receiver estimates optical flow locally for recursive interpolation between decoded depth maps~\cite{jiang2018superslomo}, so no flow field needs to be transmitted.
For the RGB stream, a perceptual image codec~\cite{muckley2023msillm} encodes the initial full-resolution keyframe.
Subsequent updates reuse previously decoded references and selectively refresh foreground regions, with full-frame updates available for substantial scene changes.
A frozen depth-conditioned video generator reconstructs the video at $1920\times1080$ resolution and 24\,fps without additional fine-tuning.

\Needspace{6\baselineskip}
The main contributions of this work are summarized below.

\begin{itemize}
\item \textbf{Action-driven generative transmission.}
We introduce a video transmission framework that separates visual appearance from scene dynamics through sparse RGB references and a geometric action proxy.
The framework supports independent control of the two streams and exploits a pretrained generative prior at the receiver.

\item \textbf{Efficient coding of geometry and appearance.}
Background stabilization reduces the mean depth bitrate by 19.0\% compared with encoding the original depth estimates.
Selective foreground updates reduce the mean RGB bitrate by 50.1\% compared with encoding each reference as an independent full frame.

\item \textbf{Ultra-low-bitrate 1080p video reconstruction.}
We evaluate the proposed framework on 108 native-1080p sequences covering broadcast portraits, fixed surveillance, indoor interactions, and general static scenes.
The default configuration achieves a mean payload bitrate of 6.44\,kbps with a DISTS of 0.085.
A single-keyframe configuration with depth sampled at 1.5\,fps reduces the mean bitrate to 2.33\,kbps across the full benchmark and achieves an average of 0.90\,kbps on eight selected sequences (Fig.~\ref{fig:teaser}).
\end{itemize}

\section{Methodology}\label{sec:method}
\subsection{Framework Overview}\label{subsec:overview}

\begin{figure}[tbp]
\centering
\includegraphics[width=\textwidth]{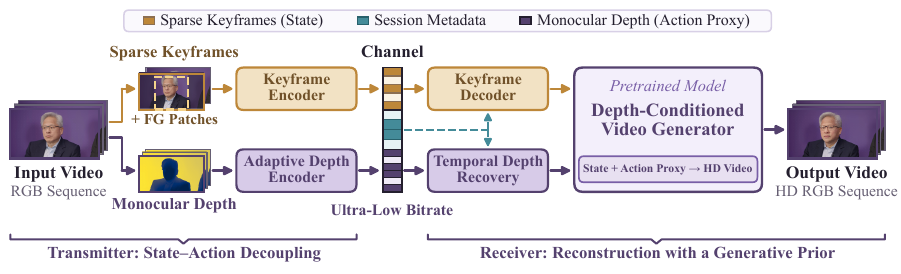}
\caption{Action-driven generative transmission. The upper branch carries an initial RGB image and any subsequent appearance updates. The lower branch carries coded monocular depth samples as an action proxy. The receiver reconstructs the visual references and interpolates depth before passing both to a frozen video generator. In the single-keyframe configuration, the upper branch carries only the initial image.}\label{fig:overview}
\end{figure}

As shown in Fig.~\ref{fig:overview}, the sender transmits full-resolution RGB references and lower-resolution depth maps at different rates.
The first RGB reference covers the entire frame, and subsequent updates can reuse parts of an earlier reference.
The sender samples depth at regular intervals throughout the sequence to track changes in visible geometry.
Timing metadata identify the source frame corresponding to each reference and depth sample.

At the receiver, the RGB decoder reconstructs each reference from a full image or by applying foreground patches to a previously decoded reference.
After interpolating the decoded depth maps to the output frame rate, the receiver passes them along with the RGB references to a pretrained depth-conditioned video generator~\cite{xi2026vdn}.
In both configurations, the same frozen generator synthesizes $1920\times1080$ frames directly.
The sender controls the bitrate by choosing how often to sample depth and whether to send further RGB updates.

\subsection{State and Action in Recorded Video}\label{subsec:state_action}

For a source sequence $X_{1:T}$ of $T$ RGB frames, let $\mathcal K$ and $\mathcal D$ denote the time indices of the transmitted RGB references and depth maps, respectively.
The first frame always serves as an RGB reference, so $1\in\mathcal K$.
At time $k$, the reconstructed reference $\widehat K_k$ includes any regions reused from earlier references.
Writing $\widehat D_d$ for the depth map decoded at time $d$, we define the two inputs to the generator as
\begin{equation}
  \widehat S = \{(k,\widehat K_k) \mid k\in\mathcal K\},
  \qquad
  \widehat A_{1:T} = \mathcal I\bigl(\{(d,\widehat D_d) \mid d\in\mathcal D\}\bigr),
  \label{eq:state_action}
\end{equation}
where $\mathcal I$ recovers a depth map for each output frame.
The generator reconstructs the sequence as
\begin{equation}
  \widehat X_{1:T} = G_{\theta}\bigl(\widehat S,\widehat A_{1:T}\bigr).
  \label{eq:generation}
\end{equation}
The fixed parameters $\theta$ of $G_{\theta}$ encode a visual prior learned from video.
The two inputs condition synthesis on the scene and motion observed in the source.

The RGB references that form the \emph{state} $\widehat S$ contain geometric information, but their main role is to anchor the appearance of people, objects, and backgrounds.
The \emph{action proxy} $\widehat A_{1:T}$ describes how visible geometry changes between references.
For example, two clips may begin with the same portrait and then diverge as the speaker turns left in one clip and raises a hand in the other.
The depth sequences distinguish these movements even before the next RGB update.

For recorded video, the sender infers this guidance from the visible effects of motion without access to the underlying commands.
The term \emph{action-driven} refers to the separation of this guidance from appearance updates in the transmission system.
Our implementation uses recovered depth maps for guidance, making the generator \emph{geometry-conditioned}.

Equation~\eqref{eq:generation} also shows which changes the receiver cannot distinguish.
Consider two clips in which the text on a display differs only between successive RGB references.
If the references and decoded depth samples are identical across the clips, $G_{\theta}$ receives the same inputs in both cases.
The generated text may be legible, but neither stream tells the receiver which version appeared on the display.
Sampling the unchanged depth map more frequently provides no further evidence, whereas an RGB update covering the display can resolve the ambiguity.

\subsection{Monocular Depth as an Action Proxy}\label{subsec:geometry_first}

The sender estimates monocular depth from the source RGB video.
Each map records the layout of surfaces visible from the camera.
Across successive maps, moving depth boundaries trace changes in silhouette, and a change in the nearest surface at a pixel can indicate an occlusion.
These observations capture the combined effects of camera and object motion without requiring the sender to track each object separately or decompose the scene into rigid parts.

The decoder needs depth across the image as seen from the source viewpoint.
Contours alone leave surface interiors unspecified, and irregularly spaced depth samples require the encoder to signal their locations.
Point clouds and multi-view depth formats~\cite{muller20133dhevc,schwarz2019pcc} can carry more spatial information than this single view requires.
We therefore retain the image grid and encode the depth maps as single-channel video.
The grid fixes each sample's location implicitly.
Spatial prediction exploits smooth regions within a map, while temporal prediction exploits boundaries that persist across maps.
Section~\ref{subsec:res_carrier} compares this approach with alternative representations in terms of bitrate and the fidelity of reconstructed depth edges.

\subsection{Background-Stabilized Depth Coding}\label{subsec:adaptation}

Temporal prediction becomes less efficient when depth estimates fluctuate on stationary surfaces.
Even with a fixed camera, a change in exposure or a person walking past a wall can alter the estimated depth across much of the wall, forcing the encoder to spend bits on apparent motion.
Holding the first depth map fixed would suppress these fluctuations but would also freeze the person's silhouette.
We therefore stabilize depth only in regions identified as persistent background and retain the evolving estimates in active regions.

At the moving silhouette, a pixel may show the wall, then the person, and finally the wall again.
Treating that pixel as background throughout would erase part of the silhouette.
To check whether the bitrate savings come at the expense of foreground motion, we measure foreground depth accuracy and temporal motion correlation alongside the bitrate of the full depth stream (Section~\ref{subsec:res_carrier}).

The sender samples the stabilized maps at 6\,fps in the default configuration and at 1.5\,fps in the single-keyframe configuration.
It encodes the sampled sequence with two-pass monochrome AV1~\cite{han2021av1}, using inter-frame prediction to reuse the stable background across samples.
Prediction residuals remain internal to the codec.
The decoder reconstructs each sampled depth map in full, including the background, before temporal interpolation at the receiver.

\subsection{Temporal Depth Recovery at the Receiver}\label{subsec:temporal}

The generator requires a depth map for each output frame.
At 24\,fps, a depth sampling rate of $f_D$ frames per second leaves $h=24/f_D$ frame intervals between consecutive transmitted maps.
The receiver fills each gap by recursive midpoint interpolation.
Given two available maps at indices $i<j$ with $j-i$ even, it computes
\begin{equation}
  \widetilde D_{(i+j)/2}
  = \mathcal M\bigl(\widetilde D_i,\widetilde D_j\bigr),
  \qquad \widetilde D_d=\widehat D_d \quad (d\in\mathcal D),
  \label{eq:midpoint}
\end{equation}
where $\mathcal M$ is an optical-flow-based midpoint interpolator.
The receiver repeats this operation on each half of the interval until adjacent maps are one output frame apart.
The resulting sequence $\widetilde D_{1:T}$ serves as the action proxy $\widehat A_{1:T}$ in Eq.~\eqref{eq:state_action}.
The receiver estimates flow locally, so the sender need not transmit a separate optical-flow stream.

For $h=2^m$, recovering the $h-1$ intermediate maps takes $m$ rounds.
At 6\,fps, the receiver first estimates the midpoint at $i+2$ from the transmitted maps at $i$ and $i+4$, then uses that midpoint to fill positions $i+1$ and $i+3$.
At 1.5\,fps, interpolation spans fifteen intermediate maps over four rounds, so an error in the first midpoint can propagate through the remaining three rounds.

The wider gap also limits what the receiver can infer.
An object may enter and leave a region in the two thirds of a second between samples, leaving little evidence of its passage in either map.
In a streaming system, interpolation must wait for the later depth sample, which introduces a buffering delay.

\subsection{Inter-Referenced RGB Keyframes}\label{subsec:appearance}

The RGB stream begins with a full-resolution keyframe that establishes the appearance of the entire scene.
The sender uses the same perceptual image codec~\cite{muckley2023msillm} for this keyframe and all subsequent updates.
To decide which regions to refresh, the encoder uses previously decoded references so that it works from the same image content available to the receiver.

For localized changes, the encoder compensates for mild differences in global illumination and codes the affected regions as foreground patches.
The receiver composites the decoded patches with the compensated reference $R_k$ to reconstruct the full RGB anchor $\widehat K_k$.
Let $\Omega_k$ denote the combined support of the patches, including their blending margins.
For each image location $p$ outside this region, the reconstructed anchor satisfies
\begin{equation}
  \widehat K_k(p) = R_k(p) \qquad \text{for }p\notin\Omega_k.
  \label{eq:reference_reuse}
\end{equation}
Within $\Omega_k$, the decoded patches supply new appearance information.
In a studio interview, for instance, a patch can update the speaker's face while leaving the surrounding background intact.
The size and content of the patches determine how many bits this saves relative to coding the full frame.
When a scene cut or large camera movement makes the reference unsuitable for reuse, the encoder sends a new full frame.
Either form of refresh gives the generator a full-resolution anchor.

The default configuration allows both types of refresh throughout the sequence.
In the single-keyframe configuration, $\mathcal K=\{1\}$, so the initial RGB image remains the sole appearance reference.
Depth still guides changes in geometry, but the receiver has no later RGB observation with which to correct errors in surface appearance.

\section{Results}\label{sec:results}

\subsection{Experimental Setup}\label{subsec:setup}

The benchmark consists of 108 native-1080p sequences ranging from 19 to 60\,s in duration (mean 41.5\,s).
We tested both configurations on all 46 broadcast portraits, 38 fixed surveillance clips, 12 indoor interactions, and 12 general static scenes.
In the default configuration, the sender samples depth at 6\,fps and can refresh the RGB reference throughout the sequence.
In the single-keyframe configuration, it sends only the initial RGB frame and samples depth at 1.5\,fps.
Both use the same frozen generator.
Section~\ref{subsec:res_extreme} examines eight selected sequences in which the single-keyframe bitrate approaches 1\,kbps.

The baseline codecs were H.264~\cite{wiegand2003h264}, HEVC~\cite{sullivan2012hevc}, AV1~\cite{han2021av1}, GenRA~\cite{zhao2026genra}, and GVC~\cite{chen2026gvc}.
We measured bitrates directly from the encoded bitstreams.
Because the codecs operate at different rates, we report reconstruction quality together with the bitrate achieved at each setting.
For our method, we report the combined RGB and depth payload unless otherwise indicated.

For each sequence, we sampled 32 frames at uniform intervals and compared them with the corresponding frames of the $1920\times1080$, 24\,fps source.
We measured pixel and structural fidelity with PSNR and MS-SSIM~\cite{wang2003msssim}, and perceptual similarity with DISTS~\cite{ding2020dists} and LPIPS~\cite{zhang2018lpips}.
FID~\cite{heusel2017fid} compares the two distributions of $3{,}456$ sampled frames.
We also compared features extracted from each pair of corresponding frames using CLIP~\cite{radford2021clip} and DINO~\cite{caron2021dino}.
For the broadcast portraits, we repeated the PSNR and LPIPS measurements within the face regions.

To measure changes between adjacent frames, we sampled eight evenly spaced groups of four consecutive frames per sequence.
Each group contributes three pairs, giving $2{,}592$ pairs in total.
We computed the warping error $E_{\mathrm{warp}}$ using backward flow estimated by RAFT on the source frames~\cite{teed2020raft} and a forward--backward occlusion mask~\cite{lai2018temporal}.
We measured similarity between adjacent frames in DINO feature space ($\text{t-DINO}$) and in pixel space ($\mathrm{TF}$, one minus the mean absolute difference between normalized frames).
To assess whether the reconstruction follows the source over time, we compared the two videos at both the clip and frame-pair levels.
For each clip, we took the absolute difference between its reconstructed and source $\mathrm{TF}$ scores and averaged these differences across clips to obtain $|\Delta\mathrm{TF}|$.
For each frame pair, we computed DISTS between the two source frames and between the two reconstructed frames.
We report the mean absolute difference between these scores as $\Delta\text{-DISTS}$.

\subsection{Depth Coding and Background Stabilization}\label{subsec:res_carrier}

We first measured how well the decoder recovered depth boundaries before RGB synthesis (Table~\ref{tab:carrier}).
Even on the stratified subset of stationary scenes, holding the first depth map fixed throughout each clip gave an Edge-F1 of only 0.585 at 0.11\,kbps.
Encoding successive low-resolution depth maps as a 2D video raised Edge-F1 to 0.868 at 3.35\,kbps.
The handcrafted pixel predictor and the explicit contour encoder both used more bits and scored lower on Edge-F1.

\begin{table}[tbp]
\small
\caption{Depth bitrate and edge fidelity on a stratified set of stationary scenes. The highlighted row gives the representation used in our system.}\label{tab:carrier}
\setlength{\tabcolsep}{11pt}
\begin{tabularx}{\textwidth}{Xccc}
\toprule
Representation & Depth Bitrate & Oracle Rate / Bitrate & Depth Edge-F1 \\
 & (kbps, $\downarrow$) & ($\times$) & ($\uparrow$) \\
\midrule
Full-Rate H.264 Depth Oracle & 182.12 & \phantom{000}1.0$\times$ & 1.000 \\
\rowcolor{rowhl}\textbf{2D Video Depth} & \phantom{00}\textbf{3.35} & \phantom{00}\textbf{54.4$\times$} & \textbf{0.868} \\
Handcrafted Pixel Predictor & \phantom{0}14.41 & \phantom{00}12.6$\times$ & 0.760 \\
Explicit Contour Coding & \phantom{0}31.56 & \phantom{000}5.8$\times$ & 0.531 \\
Static First-Frame Depth & \phantom{00}0.11 & 1655.6$\times$ & 0.585 \\
\bottomrule
\end{tabularx}
\end{table}

A potential cost of background stabilization is the loss of foreground motion near object boundaries.
We tested for this effect on all 108 sequences, using two-pass monochrome AV1 at 6\,fps followed by interpolation to 24\,fps.
Stabilization reduced the bitrate on every sequence, bringing the mean from 3.05 to 2.47\,kbps ($19.0\%$).
Foreground depth PSNR changed little (32.32 to 32.36\,dB), and motion correlation improved on 80 of the 108 sequences, rising from 0.520 to 0.549 on average.

\subsection{Comparison with Standard and Generative Codecs}\label{subsec:res_baselines}

\begin{table}[tbp]
\small
\caption{Comparison at the evaluated operating points on 108 sequences ($1920\times1080$, 24\,fps). Bold values mark the best result in each column.}\label{tab:baselines}
\setlength{\tabcolsep}{5.5pt}
\begin{tabularx}{\textwidth}{Xcccccccc}
\toprule
Scheme & Bitrate & PSNR & MS-SSIM & DISTS & FID & LPIPS & CLIP & DINO \\
 & (kbps, $\downarrow$) & (dB, $\uparrow$) & ($\uparrow$) & ($\downarrow$) & ($\downarrow$) & ($\downarrow$) & ($\uparrow$) & ($\uparrow$) \\
\midrule
\rowcolor{rowhl}Ours & \phantom{0}\textbf{6.44} & 23.52 & 0.854 & \textbf{0.085} & \textbf{24.41} & 0.178 & \textbf{0.931} & \textbf{0.965} \\
\midrule
H.264~\cite{wiegand2003h264} & 30.12 & 25.57 & 0.829 & 0.218 & 99.76 & 0.404 & 0.840 & 0.840 \\
HEVC~\cite{sullivan2012hevc} & 30.46 & 26.18 & 0.848 & 0.196 & 84.20 & 0.386 & 0.846 & 0.875 \\
AV1~\cite{han2021av1} & 67.43 & \textbf{29.90} & \textbf{0.931} & 0.113 & 35.41 & 0.213 & 0.907 & 0.953 \\
\submidrule
GenRA~\cite{zhao2026genra} & 20.04 & 24.49 & 0.843 & 0.088 & 39.26 & \textbf{0.168} & 0.907 & 0.950 \\
GVC~\cite{chen2026gvc} & 95.40 & 26.49 & 0.876 & 0.116 & 40.11 & 0.214 & 0.891 & 0.941 \\
\bottomrule
\end{tabularx}
\tablenote{FID is computed over $3{,}456$ frames. The main benchmark uses CRF~51 for H.264 and HEVC, CRF~63 for AV1, and the lowest published operating points for GenRA and GVC. Our 6.44\,kbps payload corresponds to $0.00054\%$ of the uncompressed 1080p24 RGB24 rate (1.194\,Gbps).}
\end{table}

The mean bitrate of the default configuration was 6.44\,kbps for the payload alone and 6.51\,kbps including session metadata.
At the operating points in Table~\ref{tab:baselines}, it achieved the lowest DISTS and FID and the highest CLIP and DINO similarities.
All three conventional codecs achieved higher PSNR.
AV1 at 67.43\,kbps had the largest PSNR advantage over our method (6.38\,dB), yet its DISTS was higher (0.113 versus 0.085).
This difference illustrates the trade-off between pixel accuracy and perceptual similarity~\cite{blau2018perception}.

Of the two generative codecs, GenRA came closest to our method in DISTS.
At 20.04\,kbps, its DISTS was 0.088 and its LPIPS was slightly lower than ours (0.168 versus 0.178).
GVC operated at 95.40\,kbps and achieved higher PSNR than either method, with higher errors on both perceptual measures.

\begin{figure}[tbp]
\centering
\includegraphics[width=\textwidth]{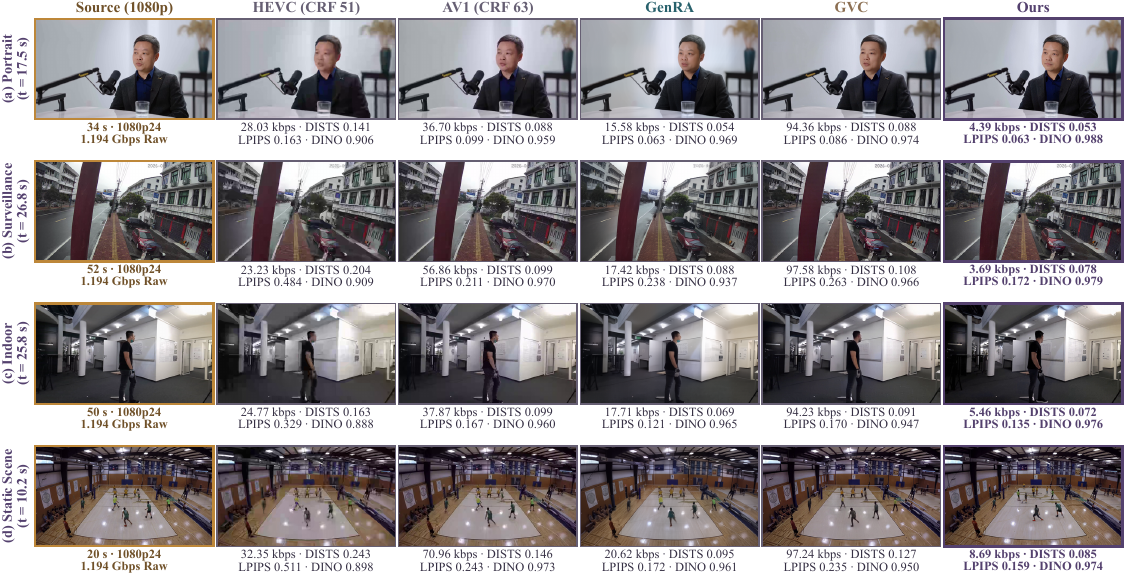}
\caption{Visual comparison at the operating points in Table~\ref{tab:baselines}. The rows show (a) a broadcast interview, (b) a street scene, (c) an indoor interaction, and (d) a sports court filmed from a fixed camera. None of the frames shown is an RGB anchor.}\label{fig:full_comp}
\end{figure}

In the interview and street views (Fig.~\ref{fig:full_comp}a,b), the microphone and window grilles remain distinct in our reconstructions but appear blurred in the HEVC frames.
The relative performance of the generative codecs also varies by scene.
GenRA has lower DISTS and LPIPS than our method in the indoor example, but the ordering reverses on the sports court (Fig.~\ref{fig:full_comp}c,d).

\subsection{How Scene Content Affects Bit Allocation}\label{subsec:res_adaptive}

\begin{figure}[tbp]
\centering
\includegraphics[width=\textwidth]{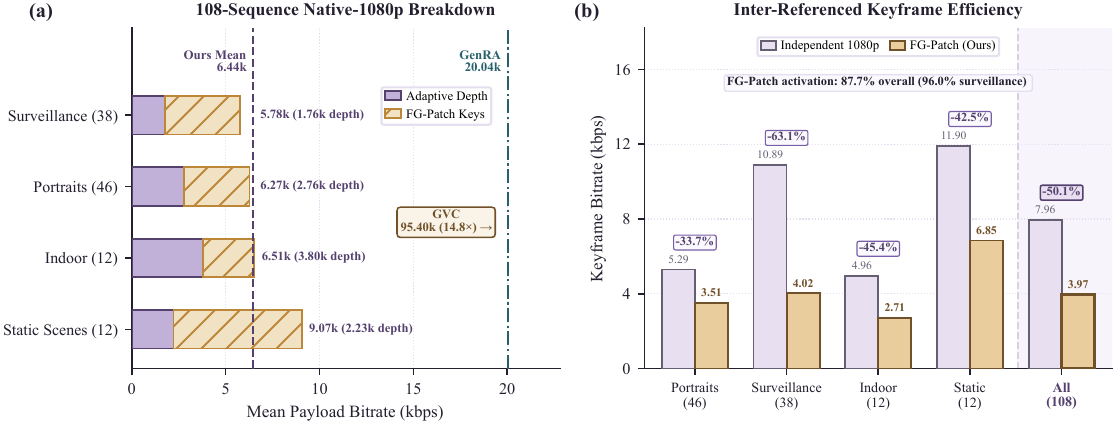}
\caption{Bit allocation across 108 sequences. (a) Mean depth and RGB payloads by scenario, with the overall mean and the GenRA and GVC bitrates for reference. (b) Keyframe bitrate with independent full frames and with inter-referenced foreground patches.}\label{fig:bit_allocation}
\end{figure}

Indoor interactions were the only category in which depth consumed more bandwidth than RGB references (Table~\ref{tab:regimes} and Fig.~\ref{fig:bit_allocation}a).
Depth accounted for 3.80 of the 6.51\,kbps used in these clips.
General static scenes had the highest total bitrate, 9.07\,kbps, of which 6.85\,kbps went to RGB references.
These clips were also the shortest, averaging 20\,s, so the initial frame contributed more to the bitrate for a given frame size.

\begin{figure}[tbp]
\centering
\includegraphics[width=\textwidth]{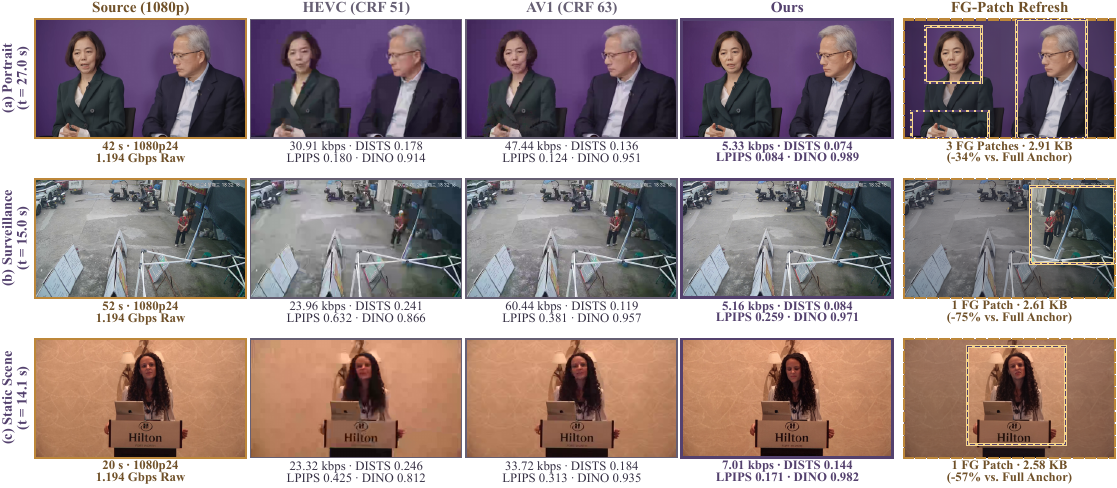}
\caption{Representative 1080p frames from a broadcast portrait, a fixed surveillance recording, and a general static scene. From left to right, the columns show the source, HEVC, AV1, our reconstruction, and the regions selected for an RGB refresh. The last column reports the patch size and the saving relative to a full anchor.}\label{fig:qualitative}
\end{figure}

The savings from each RGB update depend on how much of the reference can be reused.
In the interview (Fig.~\ref{fig:qualitative}a), three patches cover parts of both speakers and cost $34\%$ fewer bits than a full frame.
In the courtyard (Fig.~\ref{fig:qualitative}b), a single patch around the person on the right suffices, saving $75\%$.

Across the benchmark, the encoder used patches for $87.7\%$ of refreshes, cutting the mean RGB bitrate from 7.96 to 3.97\,kbps (Fig.~\ref{fig:bit_allocation}b).
The largest reduction was in fixed surveillance, where patches accounted for $96.0\%$ of refreshes and the mean RGB bitrate fell by $63.1\%$.

In broadcast portraits, full-frame scores can mask errors in the speaker's face.
Restricting the evaluation to facial regions across the 46 portraits lowered mean PSNR from 25.53 to 22.81\,dB and raised LPIPS from 0.116 to 0.151.
The corresponding facial LPIPS scores were 0.176 for GVC, 0.209 for AV1, 0.325 for HEVC, and 0.339 for H.264.

\begin{table}[tbp]
\small
\caption{Bitrate and reconstruction quality by scenario on the 108-sequence benchmark.}\label{tab:regimes}
\setlength{\tabcolsep}{4pt}
\begin{tabularx}{\textwidth}{Xccc>{\hspace{5pt}}cccccc}
\toprule
Scenario ($n$) & Depth & KF & Total & PSNR & MS-SSIM & DISTS & LPIPS & CLIP & DINO \\
 & (kbps) & (kbps) & (kbps, $\downarrow$) & (dB, $\uparrow$) & ($\uparrow$) & ($\downarrow$) & ($\downarrow$) & ($\uparrow$) & ($\uparrow$) \\
\midrule
Portraits ($46$)     & 2.76 & 3.51 & 6.27 & 25.53 & 0.896 & 0.068 & 0.116 & 0.947 & 0.977 \\
Surveillance ($38$)  & 1.76 & 4.02 & 5.78 & 21.71 & 0.804 & 0.093 & 0.238 & 0.919 & 0.967 \\
Indoor ($12$)        & 3.80 & 2.71 & 6.51 & 23.39 & 0.923 & 0.075 & 0.157 & 0.933 & 0.970 \\
Static Scenes ($12$) & 2.23 & 6.85 & 9.07 & 21.70 & 0.786 & 0.137 & 0.248 & 0.905 & 0.911 \\
\midrule
\rowcolor{rowhl}\textbf{All (108)} & \textbf{2.47} & \textbf{3.97} & \textbf{6.44} & \textbf{23.52} & \textbf{0.854} & \textbf{0.085} & \textbf{0.178} & \textbf{0.931} & \textbf{0.965} \\
\bottomrule
\end{tabularx}
\tablenote{KF denotes the RGB keyframe stream, including foreground patches. Relative to independently coded full frames, keyframe bitrate falls by $33.7\%$, $63.1\%$, $45.4\%$, and $42.5\%$ in the four scenarios, respectively, and by $50.1\%$ overall (Fig.~\ref{fig:bit_allocation}b). Rates are shown to two decimal places, so components may not sum to the displayed total.}
\end{table}

\begin{figure}[tbp]
\centering
\includegraphics[width=\textwidth]{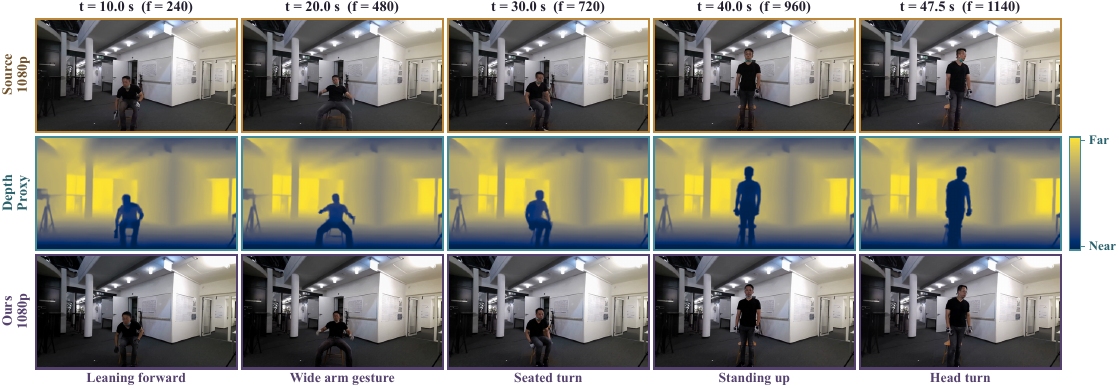}
\caption{Five frames from a 50\,s indoor sequence at 5.21\,kbps. The rows show the source, the depth maps available to the receiver, and the reconstructed video. The color scale indicates relative depth. Full-clip scores were 26.07\,dB PSNR, 0.940 MS-SSIM, 0.072 DISTS, and 0.977 DINO similarity.}\label{fig:temporal_evo}
\end{figure}

The indoor sequence in Fig.~\ref{fig:temporal_evo} shows how the two streams work together.
As the subject stands up, the depth boundary follows his legs and part of the chair comes into view.
The reconstructed frames show this change in visibility against a stable background of doorways and tripods.
Over the 50\,s clip, the sender spent nearly equal amounts on depth (2.71\,kbps) and RGB references (2.50\,kbps).

\subsection{Temporal Fidelity and the Cost of RGB Updates}\label{subsec:res_ablation}

A low warping error can arise when compression smooths away motion.
In Table~\ref{tab:temporal}, H.264 and HEVC at CRF~51 both have lower warping errors than the source itself, yet their frame-to-frame perceptual changes deviate more from the source than those of AV1.
We therefore interpret warping error alongside the two measures that compare temporal changes directly with the source.

On these measures, the default configuration was close to AV1.
The two had the same mean flicker deviation ($0.98\times10^{-3}$) and similar $\Delta\text{-DISTS}$ values ($0.37\times10^{-2}$ and $0.36\times10^{-2}$, respectively).
The difference was greater for warping error, which reached $3.84\times10^{-3}$ for our method and $2.23\times10^{-3}$ for AV1.
The single-keyframe configuration illustrates why similarity between adjacent frames alone can be misleading.
It had the highest $\text{t-DINO}$ of all the methods tested, yet both $|\Delta\mathrm{TF}|$ and $\Delta\text{-DISTS}$ increased relative to the default configuration.

\begin{table}[tbp]
\small
\caption{Temporal video fidelity on $2{,}592$ consecutive 24\,fps frame pairs across all 108 sequences. Bold marks the best non-source result for metrics where closeness to the source or lower distortion is preferable.}\label{tab:temporal}
\setlength{\tabcolsep}{11pt}
\begin{tabularx}{\textwidth}{Xcccccc}
\toprule
Scheme & Bitrate & $E_{\mathrm{warp}}$ & t-DINO & $\Delta$-DISTS & TF & $|\Delta\mathrm{TF}|$ \\
 & (kbps, $\downarrow$) & ($\times 10^{-3}$) & ($\uparrow$) & ($\times 10^{-2}$, $\downarrow$) & (ref.) & ($\times 10^{-3}$, $\downarrow$) \\
\midrule
Source 1080p (GT) & -- & 2.77 & 0.9975 & 0.00 & 0.9969 & 0.00 \\
\midrule
\rowcolor{rowhl}Ours (Default) & \phantom{0}6.44 & 3.84 & 0.9981 & 0.37 & 0.9967 & \textbf{0.98} \\
\rowcolor{rowhl}Ours (Single-KF) & \phantom{0}\textbf{2.33} & 3.62 & \textbf{0.9987} & 0.42 & 0.9974 & 1.41 \\
\midrule
H.264~\cite{wiegand2003h264} & 30.12 & 1.74 & 0.9973 & 0.43 & 0.9986 & 1.71 \\
HEVC~\cite{sullivan2012hevc} & 30.46 & 1.97 & 0.9970 & 0.44 & 0.9980 & 1.10 \\
AV1~\cite{han2021av1} & 67.43 & 2.23 & 0.9969 & \textbf{0.36} & 0.9978 & \textbf{0.98} \\
\submidrule
GenRA~\cite{zhao2026genra} & 20.04 & 3.23 & 0.9981 & 0.38 & 0.9969 & 1.22 \\
GVC~\cite{chen2026gvc} & 95.40 & 3.98 & 0.9966 & 0.80 & 0.9961 & 1.48 \\
\bottomrule
\end{tabularx}
\tablenote{We compute $E_{\mathrm{warp}}$ with backward RAFT flow and forward--backward occlusion masking on the source frames~\cite{teed2020raft,lai2018temporal}. The last column gives the mean of $|\mathrm{TF}-\mathrm{TF}_{\mathrm{GT}}|$ over clips.}
\end{table}

To isolate the cost of an RGB refresh, we compared full frames and foreground patches on ten sequences drawn from all four categories (Table~\ref{tab:ablation}a).
The depth bitrate was 2.73\,kbps in both runs.
Switching to patches nearly halved the RGB bitrate and reduced the total by $38.0\%$, from 12.05 to 7.47\,kbps.
Mean MS-SSIM remained at 0.845, and the changes in DISTS (0.099 to 0.100) and LPIPS (0.202 to 0.204) were small.

On the same ten clips, we then omitted all RGB updates after the first frame and reduced the depth sampling rate from 6 to 1.5\,fps.
The total bitrate fell to 3.13\,kbps, but DISTS rose to 0.132 and PSNR dropped by 4.38\,dB relative to the patch configuration.
This comparison measures the combined effect of the two changes.

\begin{table}[tbp]
\small
\caption{End-to-end keyframe ablation on a stratified 10-sequence subset (top) and full-benchmark single-keyframe operating point across all 108 sequences (bottom).}\label{tab:ablation}
\setlength{\tabcolsep}{4pt}
\begin{tabularx}{\textwidth}{Xccc>{\hspace{5pt}}cccccc}
\toprule
Setting / Scenario ($n$) & Depth & KF & Total & PSNR & MS-SSIM & DISTS & LPIPS & CLIP & DINO \\
 & (kbps) & (kbps) & (kbps, $\downarrow$) & (dB, $\uparrow$) & ($\uparrow$) & ($\downarrow$) & ($\downarrow$) & ($\uparrow$) & ($\uparrow$) \\
\midrule
\rowcolor{subhdr}\multicolumn{10}{l}{\textit{(a) Stratified 10-Sequence End-to-End Keyframe Ablation}} \\
Full-Frame KF ($10$) & 2.73 & 9.32 & 12.05 & 21.54 & 0.845 & 0.099 & 0.202 & 0.922 & 0.935 \\
\rowcolor{rowhl}FG-Patch (Default, $10$) & 2.73 & 4.74 & \phantom{0}7.47 & 21.69 & 0.845 & 0.100 & 0.204 & 0.919 & 0.934 \\
Single-KF + 1.5\,fps ($10$) & 0.57 & 2.55 & \phantom{0}3.13 & 17.31 & 0.763 & 0.132 & 0.300 & 0.885 & 0.876 \\
\midrule
\rowcolor{subhdr}\multicolumn{10}{l}{\textit{(b) Full-Benchmark Single-KF + 1.5\,fps Mode ($n$, mean duration)}} \\
Portraits ($46$, 42.1\,s) & 0.59 & 1.12 & \phantom{0}1.71 & 22.88 & 0.851 & 0.078 & 0.152 & 0.935 & 0.965 \\
Surveillance ($38$, 45.1\,s) & 0.40 & 2.25 & \phantom{0}2.65 & 19.88 & 0.753 & 0.101 & 0.266 & 0.907 & 0.954 \\
Indoor ($12$, 50.0\,s) & 0.72 & 0.92 & \phantom{0}1.64 & 13.49 & 0.802 & 0.125 & 0.354 & 0.876 & 0.908 \\
Static Scenes ($12$, 20.0\,s) & 0.51 & 3.84 & \phantom{0}4.35 & 18.55 & 0.694 & 0.171 & 0.336 & 0.868 & 0.854 \\
\midrule
\rowcolor{rowhl}\textbf{All (108, 41.5\,s)} & \textbf{0.53} & \textbf{1.80} & \phantom{0}\textbf{2.33} & \textbf{20.30} & \textbf{0.794} & \textbf{0.102} & \textbf{0.235} & \textbf{0.911} & \textbf{0.942} \\
\bottomrule
\end{tabularx}
\tablenote{Across all 108 clips ($3{,}456$ frames), single-keyframe mode attains 33.32 FID at 2.33\,kbps, below AV1 CRF~63 (35.41 at 67.43\,kbps), GenRA (39.26 at 20.04\,kbps), and GVC (40.11 at 95.40\,kbps).}
\end{table}

Across all 108 sequences, switching from the default to the single-keyframe configuration reduced the mean payload bitrate by $63.8\%$ to 2.33\,kbps (Table~\ref{tab:ablation}b).
At similar single-keyframe bitrates, portraits and indoor interactions differed in how much quality they lost.
Mean DISTS rose by 0.010 for portraits and by 0.050 for indoor interactions.
In the indoor clips, mean PSNR fell from 23.39 to 13.49\,dB.
Section~\ref{subsec:res_extreme} examines one such clip in which the reconstructed room appears darker than in the source.

Even a single RGB frame accounted for most of the mean payload bitrate (1.80\,kbps, compared with 0.53\,kbps for depth).
For a clip of duration $\tau$, the contribution of the initial frame is its encoded size $B_{\mathrm{KF}}$ divided by $\tau$, giving a total bitrate of $R(\tau)=R_{\mathrm{depth}}+B_{\mathrm{KF}}/\tau$.
The mean total bitrate fell from 4.19\,kbps for the shortest clips (19--20\,s) to 2.56\,kbps at 25--34\,s and 2.15\,kbps at 35--44\,s.
Even the longest clips (45--60\,s) averaged 1.88\,kbps.
Since scene content also varied across these groups, the differences cannot be attributed to duration alone.

\subsection{Native 1080p Video at \texorpdfstring{$\sim$1\,kbps}{~1 kbps}}\label{subsec:res_extreme}

We examined eight selected sequences for which the single-keyframe bitrate fell below 1\,kbps (Fig.~\ref{fig:teaser}).
They include four broadcast portraits (38--60\,s), two fixed surveillance clips (42--54\,s), and two indoor interactions (50\,s each).
Their payload bitrates ranged from 0.79 to 0.98\,kbps, with a mean of 0.90\,kbps.
The mean depth bitrate was 0.53\,kbps in both this subset and the full benchmark, to the precision reported.
The difference in mean payload bitrate therefore came almost entirely from the initial RGB frame, which contributed an estimated 0.37\,kbps in the subset compared with 1.80\,kbps across all 108 sequences.

\begin{table}[tbp]
\small
\caption{Quantitative comparison on the eight-sequence $\sim$1\,kbps cohort ($1920\times1080$, 24\,fps). Bold marks the better result within each category.}\label{tab:sub1k}
\setlength{\tabcolsep}{4.5pt}
\begin{tabularx}{\textwidth}{lXccccccc}
\toprule
Category ($n$) & Scheme & Bitrate & PSNR & MS-SSIM & DISTS & LPIPS & CLIP & DINO \\
 &  & (kbps, $\downarrow$) & (dB, $\uparrow$) & ($\uparrow$) & ($\downarrow$) & ($\downarrow$) & ($\uparrow$) & ($\uparrow$) \\
\midrule
\rowcolor{rowhl}Portraits ($4$) & Ours (Single-KF) & \textbf{0.90} & 21.97 & 0.850 & \textbf{0.111} & \textbf{0.155} & \textbf{0.893} & \textbf{0.962} \\
 & AV1 Floor & 2.16 & \textbf{26.62} & \textbf{0.882} & 0.395 & 0.271 & 0.626 & 0.776 \\
\submidrule
\rowcolor{rowhl}Surveillance ($2$) & Ours (Single-KF) & \textbf{0.88} & 20.30 & \textbf{0.706} & \textbf{0.143} & \textbf{0.380} & \textbf{0.872} & \textbf{0.893} \\
 & AV1 Floor & 1.83 & \textbf{20.80} & 0.640 & 0.435 & 0.756 & 0.709 & 0.621 \\
\submidrule
\rowcolor{rowhl}Indoor ($2$) & Ours (Single-KF) & \textbf{0.94} & 13.43 & 0.745 & \textbf{0.158} & \textbf{0.430} & \textbf{0.774} & \textbf{0.863} \\
 & AV1 Floor & 2.19 & \textbf{23.72} & \textbf{0.815} & 0.386 & 0.494 & 0.648 & 0.695 \\
\midrule
\rowcolor{rowhl}\textbf{All (8)} & Ours (Single-KF) & \textbf{0.90} & 19.42 & 0.788 & \textbf{0.131} & \textbf{0.280} & \textbf{0.858} & \textbf{0.920} \\
 & AV1 Floor & 2.08 & \textbf{24.44} & \textbf{0.805} & 0.403 & 0.448 & 0.652 & 0.717 \\
\bottomrule
\end{tabularx}
\tablenote{Across the eight clips (256 evaluated frames), cohort FID is 82.58 for Ours versus 197.11 for AV1 Floor.}
\end{table}

The \emph{AV1 Floor} baseline in Table~\ref{tab:sub1k} uses the lowest AV1 operating point we tested on these eight clips.
Its bitrates ranged from 1.74 to 2.37\,kbps, averaging 2.08\,kbps.
In each of the three categories, our reconstructions had lower mean DISTS and LPIPS, while AV1 had higher PSNR.
Across the eight clips, DISTS averaged 0.131 for our method and 0.403 for AV1.
The PSNR gap varied from 0.50\,dB in surveillance footage to 10.29\,dB in indoor interactions.

\begin{figure}[tbp]
\centering
\includegraphics[width=\textwidth]{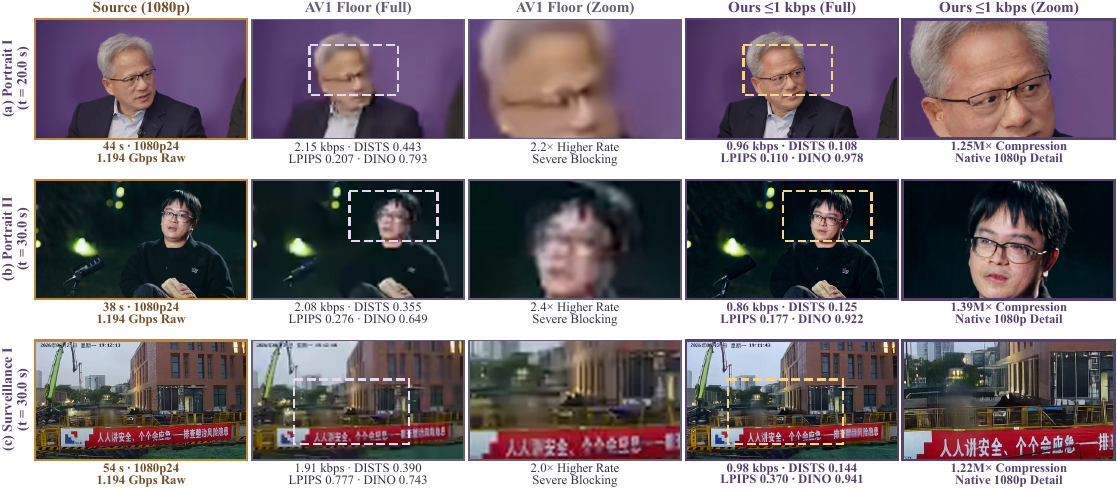}
\caption{Two broadcast interviews and a surveillance scene reconstructed from a single RGB reference and depth sampled at 1.5\,fps. The crops show the speakers' eyeglasses and lettering on a banner 20--30\,s after the initial reference.}\label{fig:extreme}
\end{figure}

\begin{figure}[tbp]
\centering
\includegraphics[width=\textwidth]{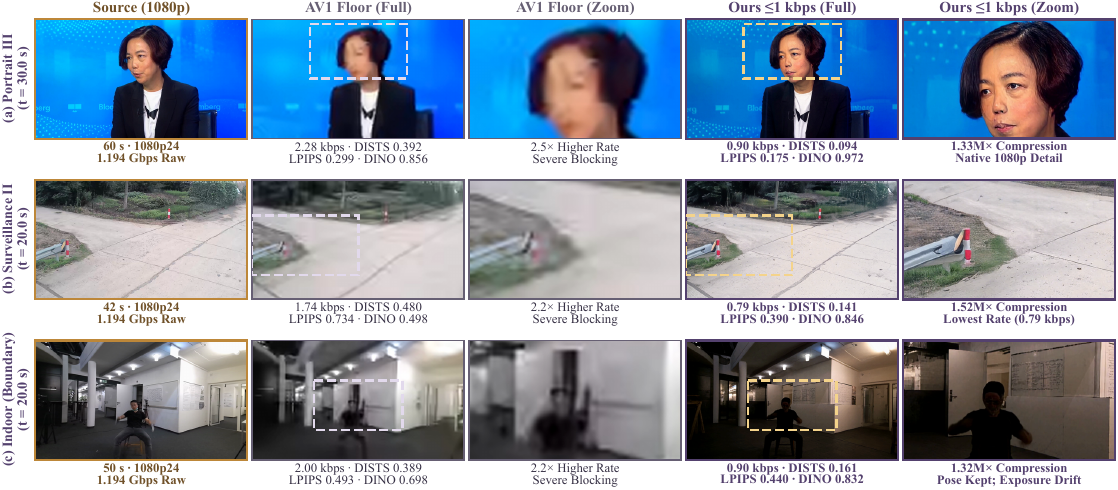}
\caption{Three more examples from the eight selected sequences. The crops show (a) a speaker halfway through a 60\,s interview, (b) a roadside barrier at 0.79\,kbps, and (c) an indoor scene with exposure drift.}\label{fig:extreme_ext}
\end{figure}

The crops in Figs.~\ref{fig:extreme} and~\ref{fig:extreme_ext} help explain why perceptual and pixel errors can differ.
In the interviews, the rims of the speakers' glasses remain distinct in the single-keyframe reconstructions.
The same is true of the lettering on the banner and the edges of the roadside barrier.
These details are harder to distinguish in the corresponding AV1 crops.
Legibility at a single instant, however, tells us little about whether the receiver would reproduce a change in the text.

The indoor example helps explain the larger PSNR gap in this category.
At 20\,s, the single-keyframe reconstruction captures the seated subject's arm position, but the room is much darker than in the source (Fig.~\ref{fig:extreme_ext}c).
The same frame in the default configuration is closer to the source in brightness (Fig.~\ref{fig:temporal_evo}).
Over the full clip, PSNR averaged 14.06\,dB at 0.90\,kbps with a single keyframe and 26.07\,dB at 5.21\,kbps with the default configuration.

\FloatBarrier
\Needspace{7\baselineskip}
\section{Conclusion}\label{sec:conclusion}

In this study, we used a pretrained video generator as a visual prior to reconstruct 1080p video at ultra-low bitrates.
Sparse RGB references anchor the appearance of the scene, while monocular depth maps guide motion.

Across 108 sequences, the default configuration averaged 6.44\,kbps and achieved the lowest DISTS (0.085) and FID (24.41) among the codecs tested, and with comparable temporal consistency. In footage from fixed surveillance cameras, reusing the background reduced the mean keyframe bitrate by $63.1\%$. Our ablation study showed that updating only foreground patches nearly halved the keyframe bitrate while preserving MS-SSIM and perceptual fidelity.

Operating near 1\,kbps depends largely on clip duration and background stability.
Across all 108 sequences, sending a single RGB keyframe and sampling depth at 1.5\,fps reduced the mean bitrate to 2.33\,kbps. At this setting, our method outperformed AV1 and GVC on DISTS (0.102) and AV1, GenRA, and GVC on FID (33.32). Moreover, on eight selected longer clips, spreading the cost of the initial keyframe over more frames brought the mean bitrate down to 0.90\,kbps.
DISTS and FID were substantially lower than for AV1 on these clips.

Even when a scene remains recognizable, fine details can differ from the source.
For example, when a sign comes into view, the depth map reveals its shape but could carry no information about the lettering. Later RGB updates are needed to capture changes in lighting and the appearance of objects entering the scene. They also help correct exposure drift, as illustrated by the 50\,s indoor clip. Changes in the background also complicate temporal reconstruction.

Rapid pans reveal previously unseen regions, and abrupt cuts disrupt optical flow correspondences.
With depth sampled at 1.5\,fps, the receiver interpolates fifteen depth maps between samples.
Without a full-frame refresh, it can miss brief movements during that interval.
It remains challenging to maintain near 1\,kbps as well as comparable quality for scenes with frequent cuts or substantial background changes.

Future work should quantify how camera motion and occlusion affect bit allocation and measure end-to-end latency for live video transmission over narrowband links.

\Needspace{22\baselineskip}
\section*{Abbreviations}
\begin{description}[leftmargin=5.5em,style=multiline,font=\sffamily\bfseries]
    \item[AI] Artificial Intelligence
    \item[AV1] AOMedia Video 1
    \item[CBM] Computation--Bandwidth--Memory
    \item[CLIP] Contrastive Language--Image Pre-training
    \item[CRF] Constant Rate Factor
    \item[DINO] Self-Distillation with No Labels
    \item[DISTS] Deep Image Structure and Texture Similarity
    \item[FID] Fr\'{e}chet Inception Distance
    \item[GenRA] Generative Video Compression via Representation Adaptation
    \item[GVC] Generative Video Compression
    \item[HD] High-Definition
    \item[HEVC] High Efficiency Video Coding
    \item[LPIPS] Learned Perceptual Image Patch Similarity
    \item[MS-SSIM] Multi-Scale Structural Similarity
    \item[PSNR] Peak Signal-to-Noise Ratio
    \item[RAFT] Recurrent All-Pairs Field Transforms
    \item[RGB] Red--Green--Blue
    \item[TF] Temporal Flickering
\end{description}

\section*{Acknowledgements}
We thank the engineering team and colleagues at the Institute of Artificial Intelligence (TeleAI) for technical support and discussions.

\section*{Declarations}

\begin{itemize}
\item \textbf{Funding:} Not applicable.
\item \textbf{Competing interests:} Xuelong Li serves as Editor-in-Chief of \textit{Vicinagearth} and will not be involved in the editorial review or publication decisions for this article. All other authors declare that they have no competing interests.
\item \textbf{Ethics approval and consent to participate:} Not applicable; this study evaluates video communication algorithms on synthetic, benchmark, and internal research recordings without human clinical or animal studies.
\item \textbf{Consent for publication:} Not applicable; no private or clinical recordings are published, and illustrative frames in Figs.~\ref{fig:overview}, \ref{fig:full_comp}, \ref{fig:qualitative}, \ref{fig:temporal_evo}, \ref{fig:extreme}, and~\ref{fig:extreme_ext} are excerpted from public broadcast interviews and benchmark scenes for non-commercial academic illustration.
\item \textbf{Data availability:} Representative quantitative metrics supporting the findings of this study are included in this published article; additional aggregated evaluation data are available from the corresponding author upon reasonable request.
\item \textbf{Code availability:} Baseline video codecs and foundational generative models referenced in this study are available from their respective public repositories.
\item \textbf{Authors' contributions:} Xuelong Li conceived the research vision, served as lead and corresponding author, and provided theoretical guidance; Xin Zhang led system implementation, experimental validation, and manuscript drafting; Yabo Chen and Haibin Huang contributed to methodology refinement and experimental analysis; Chi Zhang provided technical guidance and project coordination. All authors reviewed and approved the final manuscript.
\end{itemize}

\Needspace{10\baselineskip}
\bibliographystyle{unsrtnat}
\bibliography{references}

\end{document}